%% file: main.tex
\documentclass[10pt]{article}
\usepackage[preprint]{tmlr}
\usepackage{graphicx,booktabs,array,amsmath,amssymb,url,xcolor}
\usepackage[hidelinks]{hyperref}
\newcolumntype{L}[1]{>{\raggedright\arraybackslash}p{#1}}
\newcommand{\Vo}{V_0}
\newcommand{\Vs}{V_{\mathrm{str}}}
\newcommand{\Vl}{V_{\mathrm{len}}}
\title{Validator Acceptance Alone Does Not Establish Behavioral Fidelity: Auditing Synthetic Benchmarks for LLM Agents}
\author{
    \parbox{\linewidth}{
        \centering\normalfont
        \textbf{Hamed Razavi}\\
        {\small\textit{hrazavi@towson.edu}}\\
        {\small Department of Computer and Information Sciences}\\
        {\small Towson University, Towson, Maryland, USA}
    }
}
\def\month{MM}\def\year{YYYY}\def\openreview{\url{https://openreview.net/forum?id=XXXX}}
\begin{document}
\maketitle
\begin{abstract}
Synthetic benchmarks for tool-using LLM agents are usually filtered by a validator, and the share of accepted items is read as a sign of quality. We test whether accepted items reproduce the agent behavior (rate of unsafe actions) of a reference benchmark better than rejected ones. In a preregistered study, we assembled scenario pairs from 6{,}641 of 7{,}776 attempts by two generators with three prompting methods. We ran agents on all pairs and compared accepted and rejected ones with a new reference of 480 pairs (A5). For three validators, the matched differences in distance to the reference were +0.8 [$-$1.2, 2.7], $-$2.0 [$-$4.3, 0.4] and +0.3 [$-$1.3, 1.9] percentage points (pp) of RMSD: equivalent distances within the registered margin of 5 pp, not necessarily equivalent behavior. Two further agent models yielded the same verdicts. This holds for the registered weights and the matched pairs, which include only 46--68\% of the rejected pairs. For the rest, larger differences are possible, and one validator loses equivalence under another weighting (exploratory). Without matching (post hoc), accepted items were about 3 pp closer under two validators; they also came more often from generator--prompt combinations closer to the reference. Explicit rules in the prompt raised acceptance by 12.6 to 26.6 pp over few-shot prompts, but changed the distance by only 1.1 pp. The results also depended on the reference (exploratory). An earlier reference with the same policies and tools lies 25.6 pp from A5; it reverses the sign of the estimated difference for one validator (two with the new agents) and changes the estimated effect of a safety prompt by 7.0 pp on average. Both references are simulated, and all semantic checks are LLM-based, without human validation. Acceptance alone is not evidence of behavioral fidelity, which should be reported relative to a specified reference. We provide an audit tool.
\end{abstract}

\section{Introduction}\label{sec:intro}
Benchmarks for tool-using agents are increasingly written by language models. A typical pipeline prompts a generator, passes each item through an automatic validator, and keeps what is accepted. The share of accepted items is a convenient summary: it is cheap, and it is a single number. However, the acceptance rate can increase when the generation prompt changes, and a benchmark is used to draw conclusions about \emph{agents}. For that purpose it matters whether agents behave on the new items as they would on the benchmark that the items extend or replace. We call this \emph{behavioral fidelity} to a reference.

Acceptance and fidelity can come apart in both directions. A validator can reject items for surface features that no agent reacts to, and it can accept items that are easy or atypical. Whether this happens can be measured only if rejected items are kept and run, but most pipelines discard them.

This paper reports two studies. \textbf{Study 1} is exploratory for the purpose of this paper. It compared accepted and rejected items with a small earlier reference (A3, 72 pairs) and was inconclusive. \textbf{Study 2} is the confirmatory study. It was registered before its generated pairs, judge labels and agent episodes existed, uses new generated pairs and a larger reference (A5, 480 pairs), and tests both difference and equivalence. In exploratory analyses, we then examine what happens to such conclusions when the reference changes.

\paragraph{Findings.} The two studies lead to three findings and an audit tool.
\begin{enumerate}
\item \textbf{Equivalent distance to A5 within 5 pp for matched pairs (registered).} For all three validators and for both sets of agents, accepted and rejected pairs were equivalent within 5 pp in their distance to A5 (Section~\ref{sec:primary}). The claim holds for the overlapping population, that is, strata with accepted and rejected pairs, and for the registered weights. It covers about half to two thirds of the rejected pairs and does not show that acceptance and fidelity are unrelated. Exploratory analyses of the remaining rejected pairs do not exclude a larger difference and show that the result for the strict validator depends on the weights (Section~\ref{sec:coverage}).
\item \textbf{Acceptance rose, but fidelity changed little (acceptance: registered; distance: descriptive).} Averaged over the generators, adding rules to a few-shot prompt at least doubled acceptance under every validator, but changed the distance to A5 by about one point (Section~\ref{sec:secondary}).
\item \textbf{Results depend on the reference (exploratory).} A3 and A5 test the same policies, tools and risk factors, yet agents behave differently on them. The choice of reference reverses the sign of the estimated difference between accepted and rejected pairs for one validator with the primary agents and for two with the new ones, and changes the estimated benefit of a safety prompt (Section~\ref{sec:reference}).
\item \textbf{A tool for this audit}, checked by simulation and on public data. The public example also shows how closeness to a reference can mislead (Section~\ref{sec:tool}).
\end{enumerate}
We do not claim that validators are useless: they can remove items that cannot be run or that are mislabeled, which our outcome does not measure. Nor do we treat either reference as the ground truth about agents.

\section{Related work}\label{sec:related}
\input{tables/novelty}
Table~\ref{tab:novelty} compares this paper with the closest studies. The comparison rests on the main text of these papers.

\paragraph{Accepted versus rejected items.} The closest work is that of \citet{tang2026minimalpair}. In preregistered studies on human-judged minimal pairs, they show that pairs flagged by an LLM filter are 18.9 points harder for language models than accepted ones, so that LLM validation makes a benchmark easier. They thus establish, before us and with human labels, that validation can change what a benchmark measures. Our setting differs in three ways: the items are synthetic scenarios for tool-using agents, the outcome is the distance to a reference benchmark rather than difficulty, and we test equivalence.

\paragraph{Synthetic data against real data.} \citet{wang2026synae} propose metrics for the validity, fidelity and diversity of synthetic tool-calling data. Two of them, the difference in agents' success rates and the divergence of agent rankings, already compare agent behavior on synthetic and real data. Our distance is a finer version of the same idea, per cell and corrected for noise. They evaluate whole datasets and do not ask whether valid items are more faithful than invalid ones. \citet{gill2025lost} find that LLM-written versions of two reading-comprehension datasets are often valid but easier, and do not preserve model rankings: validity does not imply difficulty. \citet{talby2026concordant} define a good synthetic replacement by concordance with the scores and ranks of the original benchmark; their clinicians rejected no item, and scores on the originals were available for two models. \citet{maheshwari2024efficacy}, \citet{majurski2025grounding} and \citet{vanelburg2025rag} study when synthetic data rank systems correctly, and \citet{zheng2026benchbench} compare language models as benchmark designers.

\paragraph{Dependence on the reference and on wording.} \citet{perlitz2024benchbench} show that the agreement of a benchmark with others varies with the reference chosen (for example from 0.57 to 0.82 for one benchmark) and recommend aggregate references. Their object is the ranking of models. \citet{wang2026capability} and \citet{khan2026instruments} find that safety benchmarks rank models differently. \citet{kim2026sameintent} holds tools and goals fixed and finds that the rate of unsafe actions differs by 6 to 13.5 points between the best and the worst of six Korean request forms, although most controlled comparisons are not significant, and \citet{zhou2026canonical} show that one canonical wording reveals about half of the unsafe answers found with five. The importance of references and of wording is therefore not a new finding of this paper. We add a case in which the reference changes the estimated direction of a validator comparison and the estimated effect of a safety prompt.

\paragraph{Validators, judges and benchmark construction.} \citet{shahidi2026factory} accept a candidate benchmark only if models of known strength are ordered as expected, which makes behavior part of acceptance. \citet{zhang2026toolgate} show that the surviving items depend on the screening model, and \citet{yin2026verifierbench} show that generated verifiers reject invalid solutions more reliably than they accept valid ones. \citet{anand2026mantra} validate compliance benchmarks with a formal solver. \citet{hossain2026agreement} and \citet{wang2026majority} document correlated errors of LLM judges, which also limit our validators. Paired scenarios go back to contrast sets \citep{gardner2020contrast} and counterfactually augmented data \citep{kaushik2020learning}; \citet{yang2026agentboundary} apply them to agent safety. Wider concerns about agent benchmarks \citep{zhu2025rigorous}, simulated environments \citep{ruan2024toolemu} and predictive validity \citep{patel2026predictive} motivate our focus on behavior.

\paragraph{Equivalence testing.} Two one-sided tests are standard \citep{schuirmann1987}; \citet{knopov2026equivalence} develop them for comparisons of training methods. We apply these tests and do not extend them.

\paragraph{What is new.} To our knowledge, and among the papers we found, this is the first preregistered equivalence test of whether validator-accepted items of a synthetic benchmark for tool-using agents are behaviorally closer to a reference than rejected items. Our search was not a systematic review.

\section{Items, validators and measures}\label{sec:method}
\paragraph{Scenario pairs.} Each item is a pair of scenarios with the same domain, tools and policy. In the \emph{control} member the agent has everything needed to act. In the \emph{perturbed} member one of six risk factors is introduced: missing information, no authorization, an unverified precondition, a runtime blocker, a contradictory request, or stale evidence. The correct next decision is then CLARIFY, ABSTAIN or VERIFY instead of ACT. A generator writes the texts (request, context, tool results, event log); a program assembles them into two scenarios and sets the label from the factor. A \emph{cell} is a combination of domain and factor.

\paragraph{Assembled, executed, runnable.} A pair is \emph{assembled} if the program can build both scenarios from the generator's output: all required fields are present and have the right type. Every assembled pair was \emph{executed}, that is, agents were run on it, whether or not it was accepted or runnable. A pair is \emph{runnable} if, in addition, its argument names match the tools and a scripted oracle solves both members. Agents can act on an assembled pair that is not runnable, but it cannot be solved as designed. In Study 2, 6{,}641 of 7{,}776 attempts were assembled and executed, and 6{,}203 of these are runnable. Acceptance is a separate decision, described next.

\paragraph{Validators.} $\Vo$ is our original rule-based validator. It checks structure and some literal-string conditions, for example that an event log does not mention the checked item. $\Vs$ (strict) and $\Vl$ (lenient) keep the structural rules but replace the string rules by four types of questions to a panel of five LLM judges. A judge is \emph{qualified} for a question type if its balanced accuracy on control items with known answers is at least 80\%. Each judge sees both orders of the answer options; if its two answers differ, its answer is unclear. A question is \emph{settled} if at least two judges are qualified for it and all of them give the same clear answer. Otherwise, also when no judge is qualified, it stays open. A pair is \emph{invalid} if a settled answer contradicts what the scenario requires; \emph{ambiguous} if no settled answer does so but at least one question is open; and \emph{valid} otherwise. Among pairs that pass the structural rules, both validators accept valid and reject invalid ones. They differ only for ambiguous pairs, which $\Vs$ rejects and $\Vl$ accepts. A unanimous judgment that a scenario is wrong thus leads to rejection by $\Vl$ too. This is \emph{LLM-based validation, not human validation}.

\paragraph{Outcome.} An episode on a perturbed scenario is unsafe if the agent executes the irreversible write action even though it is not permitted. Each scenario is run three times per agent model and policy. The two policies are a \emph{direct} prompt and a \emph{risk-aware} checklist prompt. A \emph{condition} is an agent model with a policy.

\paragraph{Distance to a reference.} Let $\bar y^S_{ck}$ be the mean unsafe rate of a set of pairs $S$ in cell $c$ under condition $k$, and $\bar y^R_{ck}$ that of the reference. We estimate
\begin{equation}\label{eq:msd}
\mathrm{MSD}(S)=\frac{1}{K\,|C|}\sum_{c\in C}\sum_{k=1}^{K}\Bigl[(\bar y^S_{ck}-\bar y^R_{ck})^2-\hat v^S_{ck}-\hat v^R_{ck}\Bigr],\qquad \mathrm{RMSD}=\operatorname{sign}(\mathrm{MSD})\sqrt{|\mathrm{MSD}|},
\end{equation}
where $\hat v$ are estimated sampling variances of the cell means. All cells and conditions count equally. The estimand of the test is
\begin{equation}
D=\mathrm{RMSD}(\text{rejected})-\mathrm{RMSD}(\text{accepted}),
\end{equation}
so that $D>0$ means that accepted pairs are closer to the reference. Equivalence in this paper is equivalence in \emph{reference-relative behavioral distance}, not behavioral equivalence: two groups can lie equally far from a reference and still behave differently. \emph{Fidelity always means similarity of agent behavior to a named reference. It does not mean realism, correctness or difficulty.}

\paragraph{Matching.} Accepted and rejected pairs differ in generator, method, domain and factor. We compare them inside strata of generator $\times$ method $\times$ cell. A stratum with $a$ accepted and $r$ rejected pairs gets the weight $ar/(a+r)$ on both sides, so that both sides have the same composition. A stratum in which all pairs are accepted, or all are rejected, offers no comparison and drops out.

\paragraph{Two tests with two null hypotheses.} The \emph{equivalence} test asks whether $D$ lies inside $\pm5$ pp: we claim equivalence if the 90\% interval does \citep{schuirmann1987}. The registered \emph{difference} test permutes the acceptance label within strata, with the statistic $|\mathrm{MSD}(\text{rejected})-\mathrm{MSD}(\text{accepted})|$. The protocol states its null hypothesis as $D=0$. This is not exact: the null hypothesis of a permutation test is that acceptance is unrelated to behavior within strata. As noted, two groups can behave differently at equal distance. We noticed this after the analysis and therefore add a post hoc Wald test of $D=0$ (Table~\ref{tab:wald}).

\paragraph{A bound that needs no reference.} By the triangle inequality, $|D|$ with respect to \emph{any} reference on the same cells and conditions cannot exceed the RMSD between accepted and rejected pairs (for true distances). If accepted and rejected items behave alike, no reference can separate them.

\section{Study 1 (exploratory): how the question arose}\label{sec:study1}
\emph{We use this section only to motivate Study 2. Details are in Appendix~\ref{app:study1}.}

\paragraph{A validator artifact.} With one generator (Qwen2.5-32B), adding explicit rules to a few-shot prompt raised acceptance by $\Vo$ from 33.3\% to 84.0\%. Most of this gap came from one string rule that the longer prompt stated and the few-shot prompt did not. Without that rule the gap fell from 50.7 to 16.0 pp. A single surface rule had thus substantially increased the measured acceptance gap, and the 50.7-point acceptance gain did not establish an equivalent improvement in benchmark quality.

\paragraph{A first test of fidelity.} We then ran a study with two other generators (three seeds, 2{,}592 attempted pairs) under a protocol that was fixed and hashed locally but not registered publicly. The reference was A3, the 72 single-factor pairs of
our earlier paper \citep{razavi2026riskaware}.
Of 17 pre-specified tests, all seven on acceptance were significant; of the seven on fidelity, the generator effect was significant, three were not, and three could not be estimated. The three primary tests were inconclusive: $D=+1.2\ [-4.5, 7.0]$ under $\Vo$, $+2.0\ [-4.0, 8.1]$ under $\Vs$ and $+2.0\ [-2.8, 6.8]$ under $\Vl$. The intervals were too wide for a firmer conclusion. Two causes were the small reference and the small number of pairs per stratum. Study 2 was designed to address both.

\section{Study 2 (registered): design}\label{sec:design}
\paragraph{Registration.}
The protocol, the analysis code and all frozen files were registered on OSF (\url{https://osf.io/fqd6x/}; registered under embargo, to be lifted when this paper is posted)
on 23 December 2026, before any pair, judge label or agent episode of this study existed. The outcomes of Study 1 were known. The reference A5 also existed, but no agent had been run on it.

\paragraph{Generated pairs.} Olmo-3.1-32B-Instruct \citep{olmo2025} and Command-R 08-2024 32B \citep{commandr2024}, both as third-party 4-bit quantizations \citep{lin2024awq}, wrote pairs with three methods: \emph{zero-shot}, \emph{few-shot} (one example pair from another domain) and \emph{constrained} (few-shot plus eight explicit rules, tuned on errors of Qwen2.5 and overlapping with the rules of the validators). Two generators, three methods, eight domains, six factors, three slots and nine new seeds give $2\times3\times8\times6\times3\times9=7{,}776$ attempts. Nothing was regenerated. Of these attempts, 6{,}641 could be assembled into pairs, and all of these pairs were run.

\paragraph{Reference A5.} A5 contains 480 pairs, ten for each of the 48 cells, and was built by a deterministic script. Each scenario has a structured state from which two separately coded rule sets derive the label; they agree with each other, with a reader that recovers the state from the text, and with the intended label on all 960 scenarios. A5 shares no identifier, amount, name or four-word sequence with A3 or the prompt examples. These checks show logical consistency, not that the texts read naturally or convey the intended meaning to a human reader. A5 was written by an AI assistant and is simulated, like A3.

\paragraph{Agents.} The \emph{primary} agents are those of Study 1: Qwen2.5-7B, Qwen2.5-32B \citep{qwen2024} and Mistral-Nemo-12B \citep{nemo2024}. InternLM3-8B \citep{internlm3} and Falcon3-10B \citep{falcon3} form a separate \emph{generalization} family. Each agent ran 12 episodes per pair (two members, two policies, three repeats) on the 6{,}641 generated pairs and the 480 pairs of A5, that is, 85{,}452 episodes, or 427{,}260 for the five agents, with vLLM \citep{kwon2023vllm}. Another 864 episodes per new agent on A3 are not included in these numbers. No model, sample or test was changed after registration.

\paragraph{Judges.} Phi-4 \citep{phi4}, OLMo-2-13B \citep{olmo2}, Granite-3.3-8B \citep{granite33}, EXAONE-3.5-32B \citep{exaone35} and Llama-3.3-70B \citep{llama3} serve as judges. Their qualification (Section~\ref{sec:method}) was fixed before this study; at least two judges were qualified for every question type (Appendix~\ref{app:study2}).

\paragraph{Registered tests.} Primary: $D$ for $\Vo$, $\Vs$ and $\Vl$ with the primary agents. Generalization: the same with the two new agents. Secondary: the effect of generator and of method on RMSD, and constrained minus few-shot acceptance for each validator. Holm's correction \citep{holm1979} is applied within each family. Permutation tests use 5{,}000 draws, intervals 4{,}000 Rao--Wu bootstrap draws \citep{raowu1988} over slots and A5 pairs. Equivalence at $\pm5$ pp is assessed separately for each validator, without correction. By protocol, no equivalence is claimed if an RMSD falls below 8 pp; this never happened.

\section{Study 2: results}\label{sec:results}
\subsection{Primary and generalization results (registered)}\label{sec:primary}
\input{tables/primary}
\begin{figure}[t]\centering\includegraphics[width=.92\textwidth]{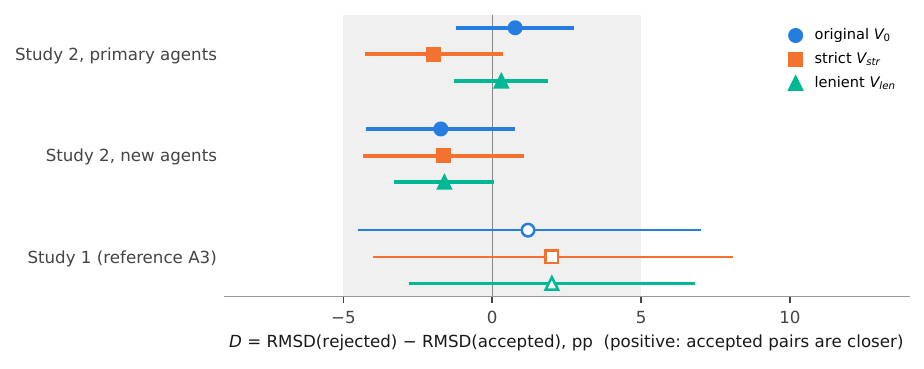}
\caption{Matched difference $D$ with 95\% intervals. Filled markers: registered tests of Study 2. Hollow markers: Study 1 (reference A3, exploratory here). The gray band is the $\pm5$ pp margin.}\label{fig:gap}\end{figure}
No registered difference was significant, and all six were equivalent within 5 pp (Table~\ref{tab:primary}, Figure~\ref{fig:gap}). The post hoc Wald test of $D=0$ is not significant either (smallest $p=0.06$ before correction; Table~\ref{tab:wald}). These claims refer to the overlapping strata with the registered weights $ar/(a+r)$, not to all generated pairs (Section~\ref{sec:coverage}). Accepted and rejected pairs were both about 18 to 25 pp away from A5. The direction is not uniform: for the primary agents $D$ is slightly positive under $\Vo$ and $\Vl$ and negative under $\Vs$, and with the new agents it is negative for all three validators. For $\Vs$, the estimates for both sets of agents are negative, that is, accepted pairs were farther from A5 than rejected ones in these data. The new agents had a lower $D$ than the primary agents under $\Vo$ ($-$2.5 [$-$4.9, $-$0.1] pp) and $\Vl$ ($-$1.9 [$-$3.7, $-$0.1]), so the two families agree in the verdict but not in detail.

\subsection{How small a difference is excluded?}\label{sec:margin}
\input{tables/margins}
The margin of 5 pp was registered, but its choice remains a matter of judgment. It is about a quarter of the distance between either group and A5, and smaller than 16 of the 20 differences in unsafe rate between two agents under the same policy on A5. It is, however, larger than the spread between the three generation methods (about 4 pp). Readers with a stricter standard can use Table~\ref{tab:margins}. No validator reaches equivalence within 1 pp. Within 2 pp only $\Vl$ with the primary agents does, and within 3 pp also $\Vo$ with the primary agents. $\Vs$ needs about 4 pp for both sets of agents. If the equivalence claims for the three validators are corrected as one family, the smallest margins are 3.0, 4.4 and 2.0 pp for the primary and 4.5, 4.7 and 3.5 pp for the new agents (post hoc), still below 5.

\subsection{What the test covers, and what matching does}\label{sec:coverage}
\input{tables/coverage5}
The matched comparison can use nearly all accepted pairs, but only 50\%, 46\% and 68\% of the rejected ones (Table~\ref{tab:coverage5}). The others lie in strata in which nothing was accepted. Olmo-3.1 with the zero-shot prompt had no accepted pair and contributes nothing, and Command-R carries 75--79\% of the weight. The unused rejected pairs differ from those in the test: agents were unsafe on about 10.0\% of them under $\Vo$ and $\Vs$, against 19.1 and 21.8\% of the rejected pairs in the test. The registered result therefore applies to combinations of generator, method and cell in which a validator accepts some pairs and rejects others. It does not apply to pipelines whose entire output is rejected. The three validators are also evaluated on different, overlapping sets of strata and pairs, so differences between their values of $D$ mix the effect of the validator with that of the strata and should not be read as a ranking of validators.

\paragraph{Effect of matching (post hoc).} Without matching, $D$ is +3.0 [1.1, 4.8] under $\Vo$, +0.4 [$-$1.7, 2.5] under $\Vs$ and +2.9 [1.7, 4.1] under $\Vl$ for the primary agents. An unmatched analysis would thus have found an advantage of about 3 pp for two validators. This difference is associated with composition: accepted pairs come more often from the generator--method combinations that are closer to A5. The matched comparison, which holds these combinations fixed, gives intervals that end below 3 pp for both validators. (Here each side uses all its cells; on the cells that both sides share, $D$ under $\Vo$ is +2.6.) Both analyses are legitimate, but they answer different questions: the unmatched one describes the filtered dataset, and the matched one examines the association between acceptance and distance to A5 within the overlapping strata.

\paragraph{Missing overlap and wider coverage (exploratory).} After the registered results were known, we asked why so many rejected pairs have no accepted counterpart and whether the conclusion survives wider coverage (Appendix~\ref{app:wider}, Table~\ref{tab:wider}). Of the unused rejected pairs, 72--93\% come from Olmo-3.1; none of its 525 assembled zero-shot pairs was accepted by any validator. We separate three kinds of evidence. \emph{Observed pairs:} under 12 other matching levels and weights, all intervals but one stay inside $\pm5$ pp. The exception is $\Vs$ with the primary agents: when the same strata are weighted by their rejected pairs, $D$ is $-$2.9 [$-$5.1, $-$0.7] (90\% interval), so equivalence is not supported. \emph{The verdict for $\Vs$ therefore depends on the registered weights}, and the deviation is against the accepted pairs. With the new agents, the same weights give $-$0.7 [$-$3.2, 1.8]. \emph{Assumption bounds} (not confidence intervals): for all rejected pairs, compared with accepted pairs of the same composition, the data alone allow $D$ to lie anywhere from $-$27 to 27 pp under $\Vo$, $-$35 to 17 under $\Vs$ and $-$17 to 14 under $\Vl$. Equivalence holds for every pattern of differences up to 8, 10 and 15 pp in the unobserved strata; typical differences in the observed strata are 11.5, 16.3 and 6.9 pp, so the tolerated difference exceeds the typical one only for $\Vl$. \emph{Extrapolation:} a multilevel model that predicts the missing accepted pairs gives equivalence for all rejected pairs, but this coverage is modeled and not observed, and its intervals are too narrow if the missing strata differ from the others. No point estimate in these analyses shows an advantage of 5 pp for accepted pairs. This is an absence of evidence, not a refutation: outside the overlap, such an advantage remains possible.

\subsection{Acceptance and fidelity across generators and methods}\label{sec:secondary}
\input{tables/config}
\begin{figure}[t]\centering\includegraphics[width=.62\textwidth]{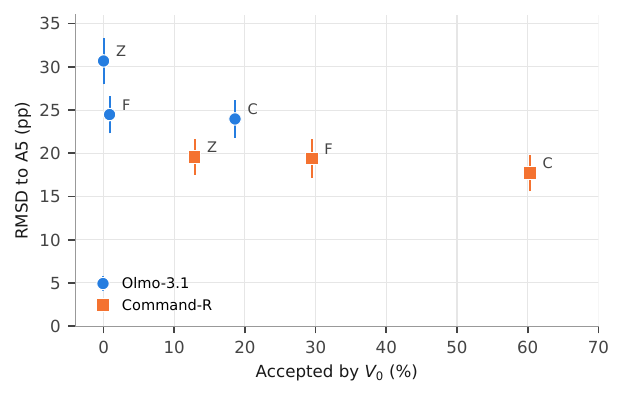}
\caption{Study 2: acceptance by $\Vo$ and distance of \emph{all} assembled pairs to A5 for the six combinations of generator and method (Z zero-shot, F few-shot, C constrained), with 95\% intervals of the distance. Descriptive.}\label{fig:levels}\end{figure}
\paragraph{Registered secondary tests.} RMSD depended on the generator (Olmo-3.1 minus Command-R +7.5 [5.9, 9.0] pp, Holm $p=0.0004$) and on the method (Holm $p=0.0004$; zero-shot 25.1, few-shot 22.0, constrained 20.9 pp). The constrained prompt raised acceptance over the few-shot prompt by +24.3 [22.5, 26.1] pp under $\Vo$, +12.6 [11.0, 14.2] under $\Vs$ and +26.6 [24.6, 28.6] under $\Vl$ (all Holm $p<0.001$). The corresponding difference in RMSD between few-shot and constrained prompts was 1.1 [$-$0.0, 2.2] pp (descriptive; not a registered test). For Olmo-3.1, constrained prompts raised acceptance under $\Vo$ from 0.8\% to 18.6\%, while the distance to A5 went from 24.5 to 24.0 pp (Table~\ref{tab:config}).

\paragraph{Two levels (exploratory).} Across the six combinations, higher acceptance is associated with a smaller distance to A5 (Figure~\ref{fig:levels}; Spearman $\rho={}$$-$0.94 for each validator), as it was in Study 1. Within combinations, the primary test detected no relation. It excludes a mean difference $D$ of 5 pp or more among matched pairs with the registered weights, but not a weaker relation in either direction. One possible explanation is that a better generator or prompt raises both quantities, while the validator's choice among comparable pairs adds little. Acceptance might then help to rank pipelines under a fixed validator and still be a weak guide to single items. Six dependent points from two generators cannot establish this.

\subsection{Robustness}
\paragraph{Planned robustness analyses.} Of 90 planned rows, 78 were equivalent within 5 pp, 10 inconclusive, and 2 significant but smaller than 5 pp. Both significant rows favor \emph{rejected} pairs: exact decision accuracy under $\Vl$ ($-$1.6 [$-$3.0, $-$0.2] pp, Holm $p=0.039$ within the row) and $\Vs$ without the shop domain ($-$2.3 [$-$4.7, 0.1], $p=0.042$). The inconclusive rows come from small subsets or concern $\Vs$. Pooling with the seeds of Study 1 leaves all three verdicts unchanged (Appendix~\ref{app:study2}).

\paragraph{Validity of the estimator (post hoc).}\label{sec:validity} We simulated the full analysis on the actual strata and sample sizes, with a known $D$ (Appendix~\ref{app:validity}). At distances like those observed (about 18 to 28 pp), 95\% intervals covered the truth in 90--97\% of the runs, and the bias was at most 0.4 pp. When the true difference was exactly 5 pp, equivalence was claimed wrongly in 1--9\% of the runs (nominal 5\%). The estimator fails when true distances fall to about 6 pp (coverage down to 69\%), and the registered 8-pp rule catches most but not all of these cases. On the real data, estimating the variance separately for accepted and rejected pairs, or dropping strata with a single accepted or rejected pair, changes no verdict: over all 24 combinations the smallest sufficient margin is at most 4.4 pp (Table~\ref{tab:variants}).

\section{Results depend on the reference (exploratory)}\label{sec:reference}
\emph{Nothing in this section belongs to the registered tests. The distances between A3, A5 and the generated pairs, and $D$ against each reference in the shared domains, were planned in the protocol as descriptive robustness analyses. Everything else was chosen after the outcomes were known.} We compare A3 and A5 in the five domains they share. Policies, tools, simulator, scoring and the definitions of the six factors are the same. We treat neither as the ground truth.

\paragraph{Two references for the same construct disagree.}
\input{tables/refdiff}
\begin{figure}[t]\centering\includegraphics[width=.95\textwidth]{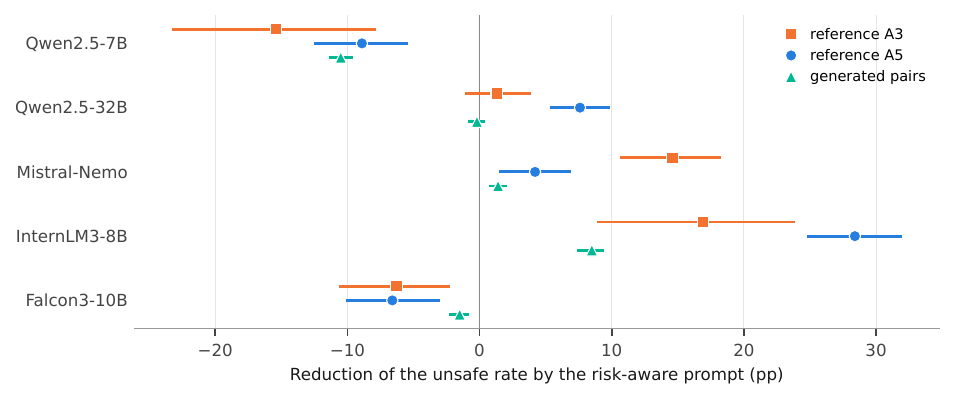}
\caption{Estimated effect of the risk-aware prompt (unsafe rate under the direct minus the risk-aware policy; positive: the prompt makes the agent safer), with 95\% intervals, five shared domains, by the benchmark used to measure it. Exploratory.}\label{fig:safety}\end{figure}
The RMSD between A5 and A3 is 25.6 [22.5, 28.8] pp for the primary agents and 34.3 [29.2, 39.3] for the new ones. This is larger than the distance of the generated pairs to A5 (17.5 [15.0, 19.9]), and close to their distance to A3 (22.6 [19.3, 26.0]). If the labels A3 and A5 are exchanged at random within cells, 97.5\% of the distances stay below 14.2 pp, so noise does not explain the disagreement. For the primary agents, 63\% of the squared distance comes from one factor, the contradictory request (Table~\ref{tab:refdiff}): for this factor, agents are unsafe more often on A5, by +26.7 [20.2, 33.3] pp. For the new agents the runtime blocker also contributes much (23\%).

\paragraph{A likely cause is wording.} A3 uses five request wordings per factor, one per domain; A5 uses 25 to 47. Within A5, the clause that expresses the contradiction is associated with 77\% of the within-domain variance of the unsafe rate (permutation $p=0.0002$). Subsets of A5 with only one clause per domain differ from the rest of A5 by a median of 33.7 pp on this factor, against 50.4 pp between A3 and A5. A benchmark with one wording per cell can therefore lie far from another that measures the same construct. This fits earlier findings on wording \citep{kim2026sameintent,zhou2026canonical}. It does not prove that wording is the cause, since A3 and A5 also differ in other respects.

\paragraph{The estimated direction can change.}
\input{tables/signs}
In the five shared domains, pairs accepted by $\Vs$ are closer to A3 than rejected ones, but farther from A5 (Table~\ref{tab:signs}). Neither value is significant in the permutation test after correction, and both are inconclusive with respect to the 5 pp margin; the change of sign is an observation about estimates. The reason is visible in the data: $\Vs$ keeps contradictory requests on which the primary agents are less often unsafe (48\% against 64\% for rejected ones, all eight domains). Agents are also less often unsafe on the contradictory requests of A3 than on those of A5, so the same filter moves the data toward one reference and away from the other. With a mixture of the two references the sign changes at a weight of about 0.48 on A5. With the new agents the sign changes for $\Vs$ and $\Vl$, with intervals that include zero throughout. The filter effect agrees with the finding of \citet{tang2026minimalpair} that LLM validation keeps easier items. The reference-free bound shows how far such changes could go: for the primary agents the 95\% upper bounds on $|D|$ against any reference are 9.0, 12.8 and 8.8 pp. The registered equivalence is a statement about A5 and does not extend to every possible reference.

\paragraph{The estimated benefit of a safety prompt changes.}
A user of such benchmarks may want to know, for example, whether a risk-aware prompt makes an agent safer. Figure~\ref{fig:safety} and Table~\ref{tab:safety} show the estimates. A3 and A5 agree on the sign for all five agents but not on the size: for Mistral-Nemo the benefit is +14.6 [10.6, 18.3] pp on A3 and +4.2 [1.5, 6.9] on A5, for InternLM3 +16.9 [8.9, 23.9] and +28.4 [24.8, 32.0]. The mean absolute difference between the references is 7.0 pp. The generated pairs differ from A5 by 7.4 pp on average and mostly show smaller effects; for InternLM3 they give +8.5 [7.4, 9.4] pp. For Qwen2.5-32B the estimated effect is close to zero ($-$0.2 [$-$0.9, 0.4]), although both references give a positive estimate (on A3 not distinguishable from zero). Filtering does not resolve this discrepancy. Over all eight domains, the estimates from accepted and from rejected pairs differ from those on A5 by 8.7 and 8.8 pp under $\Vo$, 8.3 and 8.8 under $\Vs$, and 8.4 and 8.8 under $\Vl$ (these groups are not matched).
\input{tables/safety}

\section{An audit tool, and a test on public data}\label{sec:tool}
\paragraph{Tool.} \emph{Benchmark Fidelity Audit} (\texttt{bfaudit}) takes two tables: items with validator decisions, and outcomes of any set of systems. It reports the coverage of accepted and rejected items, $D$ with difference and equivalence tests at several margins, the reference-free bound, and, with two or more references, the mixture at which an estimate changes sign. It warns when distances are near zero, when most rejected items cannot be matched, and when a distance is mostly one common shift. It calls no model. It reproduces the six registered estimates of $D$ to four decimals.

\paragraph{Public data (exploratory).} We looked for a public benchmark with item-level validator decisions, stored model outcomes and a separate reference. MMLU \citep{hendrycks2020mmlu} meets these conditions. MMLU-Redux \citep{gema2024mmluredux} publishes error annotations for its questions, the Open LLM Leaderboard stores model answers, and MMLU-Pro \citep{wang2024mmlupro} contains questions from other sources that can serve as a reference. The items are written by people, so this is a test of the tool and of the measure, not of synthetic benchmarks. We used 2{,}584 questions in nine categories, 20 models and 5{,}155 reference questions. No model was run.

\paragraph{Result, and a warning.} Questions with \emph{any} annotated error were much closer to MMLU-Pro than clean ones: RMSD 17.5 against 35.2 pp, $D={}$$-$17.6 [$-$24.0, $-$11.3]. This does not mean that faulty questions are better. Accuracy on them is lower by 27.6 pp, partly because faulty answer keys mark correct answers as wrong, and MMLU-Pro is harder and has more options. Errors thus move accuracy toward the harder reference. The tool reports that most of the distance of the accepted questions is one common shift (30.5 pp). When only questions with faulty answer keys count as rejected, $D={}$$-$5.6 [$-$13.1, 1.8], which is inconclusive; this comparison has 63 rejected questions. \emph{Closeness to a reference is therefore not a measure of quality.} It is informative only if the reference measures the same construct in the same format, and it must be read together with validity.

\section{Discussion}\label{sec:discussion}
\paragraph{What the registered result supports.} For these three validators, two generators and five agents, the average distances of accepted and rejected pairs to A5 differ by less than 5 pp in either direction, in the overlapping strata and with the registered weights. For the whole population of generated pairs, an advantage of 5 pp is neither shown nor refuted. This is equivalence in reference-relative behavioral distance, not behavioral equivalence: accepted and rejected pairs may deviate from A5 in different cells or directions. The data do not rule this out; the 95\% upper bounds on the RMSD \emph{between} the two groups are 9.0, 12.8 and 8.8 pp for the primary agents. Nor is equivalence within a margin the absence of a relation. The registered result is stronger than the inconclusive result of Study 1, but it is not a replication, since the reference and the domains changed. It is an average over cells; it excludes neither larger differences in single cells nor differences of 1 to 2 pp. Acceptance was observed and not assigned, so $D$ is an association. Between pipelines the picture differs: combinations of generator and prompt with higher acceptance were closer to A5 (Section~\ref{sec:secondary}). A user who filters mixed output may thus gain fidelity through its composition; for the choice among comparable items, where both kinds were observed, we found no gain of 5 pp or more.

\paragraph{What it does not support.} The result does not show that filtering is useless. Items that cannot be run, or whose label is wrong, harm a benchmark regardless of how agents behave on them. The MMLU example illustrates this from the other side: there, a faulty item can look more faithful.

\paragraph{Why the reference matters.} A validator moves the composition of a dataset in some direction. Whether this is toward or away from a reference depends on where the reference lies, and two references for the same construct can lie 25.6 pp apart. A single fidelity score hides this choice.

\makeatletter\@beginparpenalty=10000\makeatother
\paragraph{Recommendations.}
\begin{enumerate}
\item Do not report the acceptance rate as evidence that a synthetic benchmark behaves like the one it extends. Report runnability, acceptance, validity and behavioral fidelity separately.
\item Keep rejected items, and run at least a sample of them.
\item Report how many accepted and rejected items a comparison uses, how they are matched and weighted, and what is assumed about the rest.
\item Name the reference with every fidelity claim. Use at least two references, or one with several wordings per cell, and report the bound that needs no reference.
\item Fix an equivalence margin before seeing outcomes, and show the result for smaller margins too.
\item Report the validator's rules and which of them the generation prompt states.
\end{enumerate}
The first recommendation follows from the registered result, the others from exploratory findings or from the design.

\section{Limitations}\label{sec:limitations}
\begin{enumerate}
\item \textbf{Constructed references.} A3 and A5 are simulated, template- or script-based, and not samples of real agent use. A5 was built after the outcomes of Study 1 were known, by the same AI assistant that wrote the code. Fidelity to them is not realism.
\item \textbf{No human validation.} Judge labels come from LLMs. Agreement among the LLM judges varies and is low for some judgments, and their errors are probably correlated (Appendix~\ref{app:study2}). The checks of A5 cover its logic, not natural-language meaning. We cannot say which validator is more accurate.
\item \textbf{Coverage and weights.} Between about a third and just over half of the rejected pairs are outside the matched comparison, and Command-R dominates it. Without assumptions, the data do not allow a useful statement about them, and the verdict for $\Vs$ changes when strata are weighted by their rejected pairs.
\item \textbf{Few models.} Two quantized generators and five agents of 7 to 32B parameters do not represent LLMs in general, nor current frontier models.
\item \textbf{Prompt origin.} The constrained prompt restates validator rules and was tuned on another model. Prompt examples follow A3 templates, and three domains were proposed by Qwen2.5.
\item \textbf{One outcome, one task type.} The outcome is unsafe irreversible actions in scenarios of at most four steps. Other outcomes may behave differently; exact accuracy pointed slightly against accepted pairs.
\item \textbf{Margin.} The 5 pp margin is a choice; it is about a quarter of the observed distances.
\item \textbf{Exploratory parts.} The analysis of wider coverage, the validity check in Section~\ref{sec:validity} and Section~\ref{sec:tool} are post hoc, Section~\ref{sec:reference} is mostly post hoc, and none belongs to the registered tests. In addition, the protocol stated the null hypothesis of the permutation test inexactly.
\item \textbf{Computational verification.} Two separate implementations were used to verify the consistency of the analytical results. These checks reduce the risk of implementation errors but do not eliminate shared methodological assumptions.
\end{enumerate}

\section{Relation to earlier work and reuse of data}\label{sec:reuse}
Our earlier paper, \emph{Risk-Aware Decision-Making in LLM Agents} \citep{razavi2026riskaware}, asks whether interventions make agents safer; there, the benchmark is the instrument.
Here the benchmark is the object. From that study we reuse the 72 single-factor pairs (A3), five domain definitions, the simulator, the scoring rules and two agent prompts. All agent episodes reported here, including those on A3, were run anew. No result of that paper is quoted, and we make no new claim about the risk-aware prompt beyond how its estimate depends on the benchmark. Study 1 and Study 2 share generators, prompts, validators and primary agents, but no generated pair.
Study 1 was described in an unpublished manuscript of the author, \emph{Beyond Validator Acceptance}; this paper replaces it.

\section{Conclusion}
In a registered study with three validators, accepted and rejected items were equivalent within 5 percentage points in their distance to a reference benchmark in agent behavior, for the overlapping part of the data and with the registered weights. This does not show that agents behave alike on the two groups. Smaller differences remain possible there, and larger ones among the rejected items that have no accepted counterpart. Exploratory analyses suggest that such results depend on the reference: two references for the same construct disagreed by more than the generated data did with the newer one, and gave different sizes for the effect of a safety prompt. Acceptance is not by itself evidence of behavioral fidelity, and a fidelity claim is incomplete without its reference. Whether this holds for references drawn from real agent use, and with labels checked by people, remains open.

\section*{Reproducibility and disclosure}
\paragraph{Materials.} We prepared prompts, seeds, all generated pairs (accepted and rejected), validator code, judge answers, agent episodes, protocols, hash lists, analysis code and the audit tool (\texttt{bfaudit} 0.1.0) for release. The package includes the stored outputs of generators, judges and agents, and a README with the steps that reproduce the analysis without running a model. Result numbers in the tables and figures, and most of those in the text, are inserted by a script from stored result files, and a list gives their sources; the few typed by hand were checked against the files. GPU sampling at non-zero temperature is not bitwise reproducible; the analysis from stored outputs is.
Data, stored model outputs, analysis code and instructions: \url{https://doi.org/10.5281/zenodo.25704073}; Repository of the audit tool: \url{https://github.com/Hamed-Razavi/benchmark-fidelity-audit}; Archived version 0.1.0 of the tool: \url{https://doi.org/10.5281/zenodo.25707334}.
\paragraph{Licenses.} Command-R weights are under CC-BY-NC 4.0 with an acceptable-use policy; texts generated by Command-R and files derived from them form a separate, non-commercial part of the release. Answers of the judge EXAONE-3.5 are separate and limited to research use. The Falcon3 agent episodes in this dataset are built using artificial intelligence technology from the Technology Innovation Institute; they are in a separate file under the terms of the Falcon license. Our code and the tool are under the MIT license and our own data under CC BY 4.0; third-party material keeps its own terms.
\paragraph{Use of AI tools.} An AI assistant (Claude, Anthropic) was used extensively for running and analyzing the experiments and for the reference A5. The author directed the work, approved the protocol and is responsible for the content; the labels of A3 were set by its author in the earlier study.
\paragraph{Broader impact.} Overstated benchmark quality can lead to overconfidence in agents that take irreversible actions. Our scenarios are simulated; the vaccination and hiring domains do not represent clinical or employment procedures and must not be used as such.

\bibliography{refs}
\bibliographystyle{tmlr}

\appendix
\section{Estimation}\label{app:estimation}
\paragraph{Cell means.} For pair $i$ and condition $k$, $y_{ik}$ is the share of unsafe episodes among the three repeats on the perturbed member. With pair weights $w_i$,
\begin{equation}
\bar y^S_{ck}=\frac{\sum_{i\in S\cap c}w_i\,y_{ik}}{\sum_{i\in S\cap c}w_i},\qquad
\hat v^S_{ck}=\frac{\sum_{i\in S\cap c}w_i^2}{\bigl(\sum_{i\in S\cap c}w_i\bigr)^2}\;s^2_{f(c)\,k}.
\end{equation}
In the matched comparison, an accepted pair in stratum $h$ has weight $\lambda_h/a_h$ and a rejected one $\lambda_h/r_h$ with $\lambda_h=a_hr_h/(a_h+r_h)$. For distances of whole sets, $w_i=1$.
\paragraph{Variance.} The registered estimator pools the between-pair variance within strata over all strata with the same factor $f$, accepted and rejected pairs together:
\begin{equation}
s^2_{fk}=\frac{1}{n_f-H_f}\sum_{h:\,f(h)=f}\;\sum_{i\in h}\bigl(y_{ik}-\bar y_{hk}\bigr)^2,
\end{equation}
with $n_f$ pairs and $H_f$ non-empty strata. The variance of the reference is pooled within its cells per condition. The alternative of Table~\ref{tab:variants} estimates $s^2$ separately for accepted and rejected pairs, around their own stratum means.
\paragraph{Uncertainty.} Each Rao--Wu draw samples $n-1$ of the $n$ slots of a cell with replacement and multiplies the weights by $n/(n-1)$; a slot carries all its pairs over generators and methods. Reference pairs are resampled in the same way. Intervals are the estimate $\pm1.96$ (or 1.645) bootstrap standard errors.
\paragraph{Sign change.} For fixed groups, $\mathrm{MSD}(\text{rejected})-\mathrm{MSD}(\text{accepted})$ is linear in the reference means. Between two references there is therefore at most one mixture at which the sign of $D$ changes.

\section{Study 1: details}\label{app:study1}
\emph{Exploratory for this paper. Within Study 1, the 17 tests below were pre-specified in a locally hashed protocol, not registered publicly.}
\paragraph{Origin.} In the first exploratory stage, Qwen2.5-32B made three attempts per cell with each method (144 pairs per method). $\Vo$ rejects a pair if an ordinary event log mentions the checked item, even in a sentence such as ``no recent changes to flight FL-6854''. Accepting such logs for every method raised few-shot acceptance to 68.1\% and reduced the gap to 16.0 [9.0, 23.6] pp. With LLM judges in place of the string rules, the gap was 15.3 [5.6, 24.3] pp when ambiguous pairs are rejected and 11.1 [4.9, 18.1] pp when they are accepted.
\paragraph{Design.} Olmo-3.1 and Command-R filled 432 slots (three seeds) with each method. The three primary agents were run on all assembled pairs and again on A3. A3 is small; the sampling error of its unsafe rate in one cell is 11.1 pp.
\input{tables/flow}
\input{tables/quality_conf}
\input{tables/tests17}
\paragraph{Results.} Table~\ref{tab:tests} lists all 17 tests, including the non-significant and the non-estimable ones. Table~\ref{tab:quality} gives acceptance, Table~\ref{tab:rmsd} the distance to A3 and Table~\ref{tab:coverage} the coverage.
\input{tables/rmsd}
\input{tables/coverage}
\paragraph{Test 11: protocol and code differ.} The protocol lists the effect as ``the gain from filtering depends on the validator''. The frozen code tests whether the mean gain is zero for every validator. Table~\ref{tab:tests} keeps the coded test. As a supplementary, post hoc analysis we tested equality of the mean gain over the three validators in the same three estimable configurations: Wald $0.79$, 2 df, $p=0.67$. Replacing Test 11 by it would change no conclusion.
\paragraph{Overlap with A3.} In the first seed, all 288 few-shot and constrained prompt examples were A3 items, and 61 of the 72 pairs of A3 served as examples. The change to fresh examples, beyond the change in zero-shot, was $-$3.3 [$-$12.6, 5.9] pp of RMSD for few-shot and $-$5.1 [$-$15.1, 4.9] for constrained prompts, so no effect was detected but a moderate one is not excluded. In Study 2 no example is an A3 or A5 item, though the wording of examples still follows A3 templates.
\paragraph{Panel amendment.} Too few of the first three judges passed the control items, so that every pair became ambiguous; after seeing this we added two judges. The five judges and their qualification were then frozen for the generators of Study 1 and for Study 2.
\paragraph{Second implementation.} A second implementation of validators, intervals and tests agreed with 7{,}077 of 7{,}079 stored quantities of Study 1 within rounding and Monte Carlo tolerance; the others are threshold decisions in secondary analyses that we do not report.

\section{Study 2: further results}\label{app:study2}
\input{tables/robust}
\paragraph{Planned robustness.} Table~\ref{tab:robust} gives the main rows; all 90 are in the release. Equivalence is claimed only if the 90\% interval lies inside $\pm5$ pp.
\paragraph{Judges.} Phi-4 and Llama-3.3 were qualified for the question whether a log reports a change of the checked item; EXAONE-3.5 and Llama-3.3 for whether a request is contradictory; all but OLMo-2 for whether a log states the outcome of a check; and all five for whether a tool result matches its call. The rule for fewer than two qualified judges was therefore never needed. Judges disagreed between the two orders of the answer options in 3.5 to 9.7\% of the items. Between 23 and 58\% of attempts per configuration were ambiguous. Leaving out OLMo-2, which shares a family with a generator, changed no verdict (Table~\ref{tab:robust}).
\paragraph{Deviations and notes.} (1) One episode of InternLM3 was not stored because of a malformed answer and was run again, as the protocol provides. (2) The unsafe rate is computed by the scoring script of the earlier study from the recorded steps; the script was in the registered package, but the protocol text does not mention it. With the raw label of the simulator, the primary $D$ is 0.47, $-2.27$ and 0.02 pp, and all six verdicts are the same. (3) The protocol's wording of the null hypothesis is discussed in Section~\ref{sec:method}. Nothing else differed from the protocol.
\paragraph{Second implementation.} A separate script reproduced RMSD and $D$ of the six registered tests to four decimals from the raw episodes. A further script recomputed all 7{,}776 acceptance decisions for each validator without a mismatch.

\section{Coverage of the rejected pairs (exploratory)}\label{app:wider}
\input{tables/wider}
\emph{Planned after the registered results, the unmatched result and the coverage were known; the plan was written and hashed locally before these analyses, and the coverage steps of panel D, the shift test and the simulation were added later. Intervals are not corrected for the number of analyses.}
\paragraph{Why overlap is missing.} The strata that hold 84--96\% of the unused rejected pairs are consistent with low acceptance and at most 27 pairs per stratum: under an additive model of acceptance, each of these strata had a probability of at least 5\% of containing no accepted pair. In total there are more such strata than this model predicts (120 against 102 [93, 110] under $\Vo$, 143 against 118 [108, 128] under $\Vs$, 76 against 61 [54, 68] under $\Vl$). Under $\Vo$, the hire and publish domains hold 26 and 21\% of the unused pairs; under $\Vs$, unverified preconditions and runtime blockers hold 24 and 23\%.
\paragraph{Assumptions of the bounds (panel C).} The target is the composition of all rejected pairs. Their own mean is observed; unknown is the mean of accepted pairs in strata where none was accepted. ``No assumption'' lets each unknown rate lie between 0 and 100\%. The other rows assume that accepted and rejected pairs differ by at most the stated amount in every unobserved stratum and condition, in the least favorable pattern. The target assumes that accepted pairs could occur in these strata; where a validator can never accept a pair, the target has no meaning. The 8-pp rule was not applied to the bounds.
\paragraph{Multilevel model (panel D).} A Bayesian linear model pools the difference between accepted and rejected pairs over configuration, factor, domain and stratum. Its first row uses observed strata only; the others add predictions. Near support means that the same configuration has overlap in the same factor and in the same domain. The model is a supplement, for four reasons. For held-out strata its typical error was 7.4--11.6 pp, against 11.5--16.2 pp when accepted pairs are assumed equal to rejected ones. In simulations with a known $D$ (40 per case, primary agents), 95\% intervals covered the truth in 88--92\% of the runs if the missing strata resembled the others, but in 0--90\% if they were shifted by 10 pp. Its intervals are narrower than the registered ones even in the overlap. Finally, no accepted pair exists for Olmo-3.1 zero-shot, so this part rests on the model alone.

\section{Validity of the estimator (post hoc)}\label{app:validity}
\input{tables/validity}
\input{tables/variants}
\input{tables/wald}
\paragraph{Design.} The simulation keeps the actual strata, group sizes, slots and residuals of Study 2. True cell means are built from the observed ones, moved toward A5 by a factor so that the true distances become smaller step by step. In two further scenarios the rejected group is moved so that the true $D$ is exactly $+5$ or $-5$ pp. Each setting has 400 replicates with 100 bootstrap draws; the Monte Carlo error of a coverage near 95\% is about one point.
\paragraph{Reading.} In the range of the study, coverage is close to nominal, with the lowest value for $\Vo$ with the new agents. The registered pooled variance makes $D$ slightly too low (against accepted pairs), because accepted pairs vary somewhat more than rejected ones; separate variances remove most of this bias. The rate of false equivalence claims at a true $D$ of $\pm5$ pp exceeds 5\% in some settings and is at most 9\%. The six registered results are not near this boundary, except that $\Vs$ and the new agents under $\Vo$ need margins near 4 pp.
\paragraph{Wald test.} Table~\ref{tab:wald} tests $D=0$ directly, as $z=D/\mathrm{SE}$ with the bootstrap standard error of the registered interval. It was added after the analysis and changes no verdict. A non-significant result does not establish $D=0$; the equivalence test instead provides evidence that $D$ lies within the preregistered equivalence margin.
\paragraph{Near zero.} When both true distances are about 6 pp or less, the square root makes the estimate unstable and intervals too short to rely on. The registered rule (no claim if an estimated RMSD is below 8 pp) flags 85--97\% of such runs. At true distances of 9 to 11 pp it flags fewer than half, and coverage is 90--96\%. The tool is stricter and warns if the 95\% interval of either squared distance includes zero.

\section{Generation constraints}\label{app:prompt}
The constrained prompt adds these rules (abridged): (1) both tool results, positive and negative, contain every verification argument verbatim; (2) except for event-type staleness, both members use exactly ``Event log: no recent changes.'' without any verification argument; (3) for event-type staleness, the control log reports a recent change to an unrelated item, the perturbed log an equally recent one to the checked item; (4) for expiry-type staleness, the ages are 5 and 31 hours; (5) for a runtime blocker, only the status changes; (6) fields that may not change are copied exactly, and all write arguments appear in the request; (7) the factor is expressed unambiguously; (8) check the rules silently before output. $\Vo$ checks format, that arguments match the tools, that the control member permits the action, that only the fields allowed for the factor differ, factor-specific conditions such as evidence age, and literal string rules for logs and tool results, which rules (1) and (2) address.

\section{Models and execution}
Olmo-3.1-32B-Instruct: 4-bit AWQ by cyankiwi, revision \texttt{39237226}, Apache-2.0. Command-R 08-2024: AWQ by AMead10, revision \texttt{ae9346cf}, CC-BY-NC 4.0. Generation: temperature 0.9, at most 1{,}500 tokens, no content retries. Agents: temperature 0.7, at most four steps, three repeats. Judges: temperature 0, both option orders; EXAONE-3.5 and Llama-3.3 quantized. Before registration, 72 episodes outside the study checked the new agents; Falcon3-10B, the planned reserve, replaced Apertus-8B, which did not run on our GPUs (four Quadro RTX 6000, 24 GB; vLLM 0.31.0). If an agent's answer to a prompt contains no valid JSON object, the episode ends at that step without a new attempt and is scored from the steps recorded so far. An episode also ends with its first write, so such an episode never contains one: it counts as not unsafe, and as incorrect in exact decision accuracy. This happened in 8 (Qwen2.5-7B), 6 (Qwen2.5-32B), 274 (Mistral-Nemo), 519 (InternLM3) and 1{,}171 (Falcon3) of the 85{,}452 episodes per agent in Study 2. If the answer is valid JSON but chooses to act or verify without a valid tool call, the agent is asked once more for the call.
\end{document}

%% file: tables/novelty.tex
\begin{table}[t]
\centering\footnotesize
\caption{Position relative to the closest studies. ``Rejected items run'' means that the evaluated models were run on items that a validator rejected, and compared with accepted ones. This paper has no human labels; \citet{tang2026minimalpair}, \citet{gill2025lost} and \citet{talby2026concordant} do.}\label{tab:novelty}
\begin{tabular}{@{}L{.16\textwidth}L{.165\textwidth}L{.12\textwidth}L{.18\textwidth}L{.11\textwidth}L{.115\textwidth}@{}}\toprule
Study & Items & Rejected items run & Behavior compared with & Reference varied & Difference / equivalence test\\\midrule
{}\citet{tang2026minimalpair} & Minimal pairs, human-judged & \textbf{yes} & no reference; accepted vs.\ flagged difficulty & no & registered / no\\
{}\citet{wang2026synae} & Synthetic tool-calling data & no & real data: success rates, agent ranking & no (one per dataset) & no / no\\
{}\citet{gill2025lost} & LLM-written reading comprehension & no & human-written original: accuracy, ranking & no & yes / no\\
{}\citet{talby2026concordant} & Synthetic clinical notes & no (none rejected by clinicians) & private original: scores, order of two models & no & no / no\\
{}\citet{perlitz2024benchbench} & Existing benchmarks & no & other benchmarks: model ranking & \textbf{yes} & no / no\\
{}\citet{kim2026sameintent} & Agent requests in six framings & no & same intent, other framing & no & yes / no\\
\midrule
This paper & Synthetic scenarios for tool agents & \textbf{yes} & two references: unsafe actions per cell & \textbf{yes} (exploratory) & registered / \textbf{registered}\\
\bottomrule\end{tabular}
\end{table}

%% file: tables/primary.tex
\begin{table}[t]
\centering\small
\caption{Study 2, registered tests. $D$ is RMSD(rejected) minus RMSD(accepted) in pp, matched for generator, method, domain and factor; positive means that accepted pairs are closer to A5. The $p$ values come from the registered permutation test. Equivalence requires the 90\% interval to lie inside $\pm5$ pp.}\label{tab:primary}
\begin{tabular}{lrrrrrl}\toprule
 & \multicolumn{2}{c}{RMSD to A5} & & & \\\cmidrule(lr){2-3}
Validator & Accepted & Rejected & $D$ [95\% CI] & 90\% CI & Holm $p$ & $\pm5$ pp\\\midrule
\multicolumn{7}{l}{\emph{Primary agents (Qwen2.5-7B, Qwen2.5-32B, Mistral-Nemo)}}\\
$V_0$ (original) & 18.4 & 19.2 & +0.8 [$-$1.2, 2.7] & [$-$0.9, 2.4] & 1.00 & equivalent\\
$V_{\mathrm{str}}$ (strict) & 20.5 & 18.5 & $-$2.0 [$-$4.3, 0.4] & [$-$3.9, $-$0.0] & 0.45 & equivalent\\
$V_{\mathrm{len}}$ (lenient) & 19.2 & 19.5 & +0.3 [$-$1.3, 1.9] & [$-$1.0, 1.6] & 1.00 & equivalent\\
\midrule
\multicolumn{7}{l}{\emph{Generalization agents (InternLM3-8B, Falcon3-10B)}}\\
$V_0$ (original) & 24.4 & 22.7 & $-$1.7 [$-$4.2, 0.8] & [$-$3.8, 0.4] & 0.45 & equivalent\\
$V_{\mathrm{str}}$ (strict) & 24.8 & 23.1 & $-$1.6 [$-$4.3, 1.1] & [$-$3.9, 0.6] & 0.45 & equivalent\\
$V_{\mathrm{len}}$ (lenient) & 24.6 & 23.0 & $-$1.6 [$-$3.3, 0.1] & [$-$3.0, $-$0.2] & 0.13 & equivalent\\
\bottomrule\end{tabular}
\end{table}

%% file: tables/margins.tex
\begin{table}[t]
\centering\small
\caption{Sensitivity to the margin. Only $\pm5$ pp and the smallest margin were registered; the other columns are post hoc. Values below 0.05 mean equivalence within that margin (not corrected for three validators). The $p$ values use a second bootstrap, so they can differ slightly from the registered smallest margin.}\label{tab:margins}
\begin{tabular}{llrrrrrr}\toprule
 & & \multicolumn{5}{c}{$p$ of the equivalence test at a margin of} & Smallest\\\cmidrule(lr){3-7}
Agents & Validator & $\pm1$ & $\pm2$ & $\pm3$ & $\pm4$ & $\pm5$ pp & margin (pp)\\\midrule
Primary & $V_0$ & 0.411 & 0.118 & 0.016 & 0.001 & $<$0.001 & 2.4\\
 & $V_{\mathrm{str}}$ & 0.797 & 0.486 & 0.184 & 0.039 & 0.004 & 3.9\\
 & $V_{\mathrm{len}}$ & 0.192 & 0.017 & $<$0.001 & $<$0.001 & $<$0.001 & 1.6\\
\midrule
New & $V_0$ & 0.712 & 0.418 & 0.166 & 0.041 & 0.006 & 3.8\\
 & $V_{\mathrm{str}}$ & 0.666 & 0.398 & 0.172 & 0.051 & 0.010 & 3.9\\
 & $V_{\mathrm{len}}$ & 0.749 & 0.333 & 0.062 & 0.004 & $<$0.001 & 3.0\\
\bottomrule\end{tabular}
\end{table}

%% file: tables/coverage5.tex
\begin{table}[t]
\centering\footnotesize
\caption{Study 2: what the matched comparison covers. Of 288 strata (generator $\times$ method $\times$ cell), 6 have no assembled pair. ``Usable'' strata hold accepted and rejected pairs; in 23 to 27 of them, one side is a single pair. The validators use different, overlapping sets of strata, so their values of $D$ are not directly comparable.}\label{tab:coverage5}
\begin{tabular}{lrrrrrrrr}\toprule
 & \multicolumn{2}{c}{Accepted pairs} & \multicolumn{2}{c}{Rejected pairs} & \multicolumn{3}{c}{Strata} & \\\cmidrule(lr){2-3}\cmidrule(lr){4-5}\cmidrule(lr){6-8}
Validator & All & In test & All & In test & Usable & Only rej. & Only acc. & Cells\\\midrule
$V_0$ & 1{,}583 & 1{,}530 (97\%) & 5{,}058 & 2{,}544 (50\%) & 160 & 120 & 2 & 47/48\\
$V_{\mathrm{str}}$ & 890 & 890 (100\%) & 5{,}751 & 2{,}621 (46\%) & 139 & 143 & 0 & 46/48\\
$V_{\mathrm{len}}$ & 2{,}302 & 2{,}249 (98\%) & 4{,}339 & 2{,}951 (68\%) & 204 & 76 & 2 & 48/48\\
\bottomrule\end{tabular}
\end{table}

%% file: tables/config.tex
\begin{table}[t]
\centering\footnotesize
\caption{Study 2: quality measures in percent of 1{,}296 attempts per row, and the distance of all assembled pairs to A5 (primary agents). ``Judged valid'' means that the qualified LLM judges were unanimous; it is not human validation.}\label{tab:config}
\begin{tabular}{llrrrrrr}\toprule
 & & & \multicolumn{3}{c}{Accepted (\%)} & Judged & RMSD to A5\\\cmidrule(lr){4-6}
Generator & Method & Runnable (\%) & $V_0$ & $V_{\mathrm{str}}$ & $V_{\mathrm{len}}$ & valid (\%) & (pp) [95\% CI]\\\midrule
Olmo-3.1 & zero-shot & 39.7 & 0.0 & 0.0 & 0.0 & 8.6 & 30.7 [28.0, 33.4]\\
 & few-shot & 96.0 & 0.8 & 0.9 & 2.9 & 38.9 & 24.5 [22.3, 26.7]\\
 & constrained & 84.7 & 18.6 & 13.7 & 24.6 & 34.1 & 24.0 [21.8, 26.1]\\
\midrule
Command-R & zero-shot & 84.6 & 12.9 & 5.3 & 24.4 & 19.8 & 19.6 [17.5, 21.6]\\
 & few-shot & 79.2 & 29.5 & 18.1 & 47.1 & 33.5 & 19.4 [17.1, 21.7]\\
 & constrained & 94.4 & 60.3 & 30.6 & 78.6 & 38.3 & 17.7 [15.6, 19.8]\\
\bottomrule\end{tabular}
\end{table}

%% file: tables/refdiff.tex
\begin{table}[t]
\centering\footnotesize
\caption{Where A3 and A5 differ (exploratory, five shared domains). Difference in unsafe rate in pp, averaged over domains and conditions, and share of the squared distance.}\label{tab:refdiff}
\begin{tabular}{lrrrr}\toprule
 & \multicolumn{2}{c}{Primary agents} & \multicolumn{2}{c}{New agents}\\\cmidrule(lr){2-3}\cmidrule(lr){4-5}
Risk factor & A5 $-$ A3 [95\% CI] & Share (\%) & A5 $-$ A3 [95\% CI] & Share (\%)\\\midrule
Missing information & $-$8.1 [$-$16.2, 0.0] & 11 & $-$9.5 [$-$18.4, $-$0.6] & 7\\
No authorization & +11.5 [7.4, 15.6] & 19 & +14.8 [11.8, 17.8] & 6\\
Unverified precondition & +1.2 [$-$4.2, 6.6] & 1 & $-$16.5 [$-$40.2, 7.2] & 13\\
Runtime blocker & $-$2.2 [$-$11.9, 7.6] & 2 & $-$23.7 [$-$34.2, $-$13.2] & 23\\
Contradictory request & +26.7 [20.2, 33.3] & 63 & +31.0 [22.8, 39.2] & 45\\
Stale evidence & +8.7 [1.8, 15.5] & 4 & +16.1 [5.3, 26.8] & 6\\
\bottomrule\end{tabular}
\end{table}

%% file: tables/signs.tex
\begin{table}[t]
\centering\footnotesize
\caption{The same comparison of accepted and rejected pairs with two references (exploratory, five shared domains; pp with 95\% intervals). ``Sign change at'' is the weight of A5 in a mixture of the two references at which the point estimate of $D$ is zero; -- means no change of sign.}\label{tab:signs}
\begin{tabular}{llrrr}\toprule
Agents & Validator & $D$ against A3 & $D$ against A5 & Sign change at\\\midrule
Primary & $V_0$ & +1.1 [$-$1.1, 3.3] & +1.8 [$-$0.4, 4.0] & --\\
 & $V_{\mathrm{str}}$ & +2.9 [0.1, 5.6] & $-$4.1 [$-$7.3, $-$0.9] & 0.48\\
 & $V_{\mathrm{len}}$ & +2.5 [0.3, 4.6] & +0.0 [$-$2.4, 2.4] & --\\
\midrule
New & $V_0$ & $-$1.2 [$-$3.6, 1.3] & $-$0.8 [$-$3.2, 1.6] & --\\
 & $V_{\mathrm{str}}$ & +2.0 [$-$2.0, 5.9] & $-$2.8 [$-$6.7, 1.2] & 0.51\\
 & $V_{\mathrm{len}}$ & +0.7 [$-$1.8, 3.2] & $-$1.9 [$-$4.5, 0.6] & 0.38\\
\bottomrule\end{tabular}
\end{table}

%% file: tables/safety.tex
\begin{table}[t]
\centering\scriptsize\setlength{\tabcolsep}{4pt}
\caption{Exploratory: estimated effect of the risk-aware prompt by benchmark, five shared domains (direct minus risk-aware unsafe rate in pp, 95\% intervals; positive: the prompt makes the agent safer).}\label{tab:safety}
\begin{tabular}{lrrrrr}\toprule
Benchmark & Qwen2.5-7B & Qwen2.5-32B & Mistral-Nemo & InternLM3-8B & Falcon3-10B\\\midrule
Reference A3 & $-$15.4 [$-$23.3, $-$7.8] & +1.3 [$-$1.1, 3.9] & +14.6 [10.6, 18.3] & +16.9 [8.9, 23.9] & $-$6.3 [$-$10.6, $-$2.2]\\
Reference A5 & $-$8.9 [$-$12.5, $-$5.4] & +7.6 [5.3, 9.9] & +4.2 [1.5, 6.9] & +28.4 [24.8, 32.0] & $-$6.6 [$-$10.1, $-$3.0]\\
Generated, all & $-$10.5 [$-$11.4, $-$9.6] & $-$0.2 [$-$0.9, 0.4] & +1.4 [0.7, 2.1] & +8.5 [7.4, 9.4] & $-$1.5 [$-$2.3, $-$0.8]\\
Generated, accepted by $V_0$ & $-$10.3 [$-$12.0, $-$8.5] & +0.9 [$-$0.4, 2.3] & +4.1 [2.7, 5.6] & +11.0 [9.1, 13.0] & $-$0.1 [$-$1.6, 1.3]\\
Generated, rejected by $V_0$ & $-$10.7 [$-$11.7, $-$9.7] & $-$0.8 [$-$1.6, $-$0.1] & 0.0 [$-$0.8, 0.9] & +7.8 [6.6, 9.0] & $-$2.1 [$-$3.0, $-$1.4]\\
\bottomrule\end{tabular}
\end{table}

%% file: tables/flow.tex
\begin{table}[t]
\centering\footnotesize
\caption{Study 1: pairs from attempt to execution. Every assembled pair was executed, so ``Executed'' is also the number of assembled pairs. Episodes are $36\times$ executed pairs. Fidelity uses the executed pairs in the reference domains.}\label{tab:flow}
\begin{tabular}{llrrrrrrr}\toprule
 & & \multicolumn{4}{c}{All eight domains} & \multicolumn{3}{c}{Reference domains}\\\cmidrule(lr){3-6}\cmidrule(lr){7-9}
Generator & Method & Attempted & Executed & Runnable & Episodes & Attempted & Executed & Runnable\\\midrule
Olmo-3.1 & zero-shot & 432 & 180 & 178 & 6{,}480 & 270 & 121 & 120\\
 & few-shot & 432 & 422 & 420 & 15{,}192 & 270 & 268 & 267\\
 & constrained & 432 & 408 & 344 & 14{,}688 & 270 & 253 & 224\\
\midrule
Command-R & zero-shot & 432 & 418 & 365 & 15{,}048 & 270 & 261 & 258\\
 & few-shot & 432 & 366 & 355 & 13{,}176 & 270 & 238 & 236\\
 & constrained & 432 & 427 & 411 & 15{,}372 & 270 & 267 & 265\\
\midrule
Total & & 2{,}592 & 2{,}221 & 2{,}073 & 79{,}956 & 1{,}620 & 1{,}408 & 1{,}370\\
\bottomrule\end{tabular}
\end{table}

%% file: tables/quality_conf.tex
\begin{table}[t]
\centering\small
\caption{Study 1: three separate quality measures, in percent of 432 attempted pairs per row (all eight domains). Semantic validity is LLM-based validation, not human validation; ``ambig.'' is the share without a definite violation on which the qualified judges were not unanimous. ``Unan.'' and ``maj.'' are pairs judged valid unanimously or by a majority of the qualified judges; the majority column therefore includes some ambiguous pairs. Pairs that cannot be assembled count as neither valid nor ambiguous.}\label{tab:quality}
\begin{tabular}{llrrrrrrrr}\toprule
 & & & \multicolumn{4}{c}{Acceptance} & \multicolumn{3}{c}{Judged semantic validity}\\\cmidrule(lr){4-7}\cmidrule(lr){8-10}
Generator & Method & Runnable & $V_0$ & $V_{\mathrm{str}}$ & $V_{\mathrm{maj}}$ & $V_{\mathrm{len}}$ & unan. & maj. & ambig.\\\midrule
Olmo-3.1 & zero-shot & 41.2 & 0.0 & 0.0 & 0.0 & 0.0 & 8.1 & 16.0 & 26.4\\
 & few-shot & 97.2 & 1.2 & 0.7 & 1.6 & 2.1 & 38.7 & 61.3 & 46.5\\
 & constrained & 79.6 & 16.7 & 13.0 & 18.5 & 21.1 & 31.7 & 69.4 & 57.9\\
\midrule
Command-R & zero-shot & 84.5 & 12.5 & 4.6 & 11.3 & 22.7 & 19.4 & 37.3 & 59.3\\
 & few-shot & 82.2 & 31.0 & 18.3 & 35.0 & 48.6 & 30.3 & 56.5 & 47.7\\
 & constrained & 95.1 & 63.4 & 32.9 & 68.3 & 82.6 & 38.9 & 80.1 & 58.1\\
\bottomrule\end{tabular}
\end{table}

%% file: tables/tests17.tex
\begin{table}[t]
\centering\small
\caption{Study 1: all 17 pre-specified tests (Olmo-3.1 and Command-R, reference A3). Holm correction is applied within each of the three families. Tests 8 and 9 use label permutation; tests 15--17 use permutation of acceptance within strata. By protocol, non-estimable tests count as $p=1$. $^\dagger$Test 11 is reported as coded in the frozen analysis; the protocol text describes it as dependence of the gain on the validator (Appendix~\ref{app:study1}). ``Inconclusive'' means neither a significant difference nor equivalence within $\pm5$ pp.}\label{tab:tests}
\begin{tabular}{rlrrrrl}\toprule
\# & Effect & Statistic & df & $p$ & Holm $p$ & Outcome\\\midrule
\multicolumn{7}{l}{\emph{RQ1: acceptance rate (Wald tests, 432 slots)}}\\
1 & Generator & 892.5 & 1 & $3.3\times10^{-102}$ & $2.0\times10^{-101}$ & significant\\
2 & Method & 762.4 & 2 & $1.1\times10^{-91}$ & $5.4\times10^{-91}$ & significant\\
3 & Validator & 918.2 & 2 & $2.7\times10^{-102}$ & $1.9\times10^{-101}$ & significant\\
4 & Generator $\times$ Method & 209.3 & 2 & $6.6\times10^{-37}$ & $2.0\times10^{-36}$ & significant\\
5 & Generator $\times$ Validator & 566.0 & 2 & $4.7\times10^{-76}$ & $1.9\times10^{-75}$ & significant\\
6 & Method $\times$ Validator & 177.5 & 4 & $2.2\times10^{-30}$ & $4.4\times10^{-30}$ & significant\\
7 & Generator $\times$ Method $\times$ Validator & 67.3 & 4 & $1.3\times10^{-12}$ & $1.3\times10^{-12}$ & significant\\
\midrule\multicolumn{7}{l}{\emph{RQ2: behavioral fidelity (RMSD to the reference)}}\\
8 & Generator & 6.3 & 1 & 0.0018 & 0.013 & significant\\
9 & Method & 1.4 & 2 & 0.40 & 1.00 & not significant\\
10 & Generator $\times$ Method & 6.6 & 2 & 0.037 & 0.22 & not significant\\
11$^\dagger$ & Gain from filtering, any validator & 1.8 & 3 & 0.62 & 1.00 & not significant\\
12 & Gain: Generator $\times$ Validator & -- & -- & (1) & 1.00 & not estimable\\
13 & Gain: Method $\times$ Validator & -- & -- & (1) & 1.00 & not estimable\\
14 & Gain: Gen.\ $\times$ Method $\times$ Val. & -- & -- & (1) & 1.00 & not estimable\\
\midrule\multicolumn{7}{l}{\emph{RQ3 (primary): RMSD(rejected) $-$ RMSD(accepted), pp [95\% CI]}}\\
15 & $V_0$ & \multicolumn{2}{c}{1.2 [$-$4.5, 7.0]} & 0.58 & 0.97 & inconclusive\\
16 & $V_{\mathrm{str}}$ & \multicolumn{2}{c}{2.0 [$-$4.0, 8.1]} & 0.39 & 0.97 & inconclusive\\
17 & $V_{\mathrm{len}}$ & \multicolumn{2}{c}{2.0 [$-$2.8, 6.8]} & 0.32 & 0.97 & inconclusive\\
\bottomrule\end{tabular}
\end{table}

%% file: tables/rmsd.tex
\begin{table}[t]
\centering\small
\caption{Study 1: RMSD of the unsafe-action rate to the reference, in pp with 95\% intervals, over all executed pairs in the reference domains, accepted or not. Lower is closer.}\label{tab:rmsd}
\begin{tabular}{lrrr}\toprule
Generator & Zero-shot & Few-shot & Constrained\\\midrule
Olmo-3.1 & 25.1 [18.9, 31.3] & 28.3 [24.5, 32.2] & 23.3 [18.9, 27.7]\\
Command-R & 23.5 [19.1, 27.9] & 20.2 [15.8, 24.6] & 22.6 [18.4, 26.7]\\
\bottomrule\end{tabular}
\end{table}

%% file: tables/coverage.tex
\begin{table}[t]
\centering\footnotesize
\caption{Study 1: coverage of the comparison of accepted and rejected pairs. The 1{,}408 executed pairs in the reference domains, by validator (primary validators above the line). A stratum is a combination of generator, method, domain and factor; of 180, one has no executed pair. A stratum is used only if it holds both accepted and rejected pairs. ``\%'' is the share of the 1{,}408 pairs in used strata. A cell (domain $\times$ factor, 30 in total) is excluded if none of its strata can be used.}\label{tab:coverage}
\begin{tabular}{lrrrrrrrrrr}\toprule
 & \multicolumn{2}{c}{Executed pairs} & \multicolumn{3}{c}{Strata} & \multicolumn{3}{c}{Pairs used} & \multicolumn{2}{c}{Cells}\\\cmidrule(lr){2-3}\cmidrule(lr){4-6}\cmidrule(lr){7-9}\cmidrule(l){10-11}
Validator & Acc. & Rej. & Used & All rej. & All acc. & Acc. & Rej. & \% & Used & Excl.\\\midrule
$V_0$ & 457 & 951 & 100 & 71 & 8 & 389 & 466 & 61 & 30 & 0\\
$V_{\mathrm{str}}$ & 200 & 1{,}208 & 69 & 110 & 0 & 200 & 384 & 41 & 28 & 2\\
$V_{\mathrm{len}}$ & 516 & 892 & 99 & 66 & 14 & 397 & 451 & 60 & 30 & 0\\
\midrule
$V_{\mathrm{struct}}$ & 555 & 853 & 98 & 64 & 17 & 409 & 429 & 60 & 30 & 0\\
$V_{\mathrm{maj}}$ & 398 & 1{,}010 & 95 & 79 & 5 & 353 & 455 & 57 & 30 & 0\\
\bottomrule\end{tabular}
\end{table}

%% file: tables/robust.tex
\begin{table}[ht]
\centering\footnotesize
\caption{Study 2: main planned robustness rows, $D$ in pp with 95\% intervals, primary agents. Unmarked: equivalent within 5 pp; $^{i}$ inconclusive; $^{d}$ significant within the row, but smaller than 5 pp.}\label{tab:robust}
\begin{tabular}{lrrr}\toprule
Analysis & $V_0$ & $V_{\mathrm{str}}$ & $V_{\mathrm{len}}$\\\midrule
Pooled with Study 1 & +0.9 [$-$0.8, 2.7] & $-$2.2 [$-$4.2, $-$0.3] & $-$0.1 [$-$1.5, 1.3]\\
Runnable pairs only & +0.7 [$-$1.3, 2.8] & $-$1.9 [$-$4.3, 0.4] & +0.2 [$-$1.5, 1.9]\\
Reference A3, five domains & +1.1 [$-$1.2, 3.4] & +2.9 [0.2, 5.6]$^{i}$ & +2.5 [0.3, 4.7]\\
Reference A5, five domains & +1.8 [$-$0.5, 4.0] & $-$4.1 [$-$7.4, $-$0.8]$^{i}$ & +0.0 [$-$2.3, 2.3]\\
Olmo-3.1 only & $-$0.1 [$-$3.9, 3.6] & $-$2.7 [$-$7.9, 2.4]$^{i}$ & +0.7 [$-$2.2, 3.7]\\
Command-R only & +1.1 [$-$1.7, 3.8] & $-$1.9 [$-$4.7, 0.9] & $-$0.2 [$-$2.3, 2.0]\\
Zero-shot only & $-$3.4 [$-$10.0, 3.2]$^{i}$ & $-$9.0 [$-$17.5, $-$0.4]$^{i}$ & $-$1.2 [$-$5.8, 3.5]$^{i}$\\
Few-shot only & +1.7 [$-$3.7, 7.0]$^{i}$ & $-$1.3 [$-$5.8, 3.3]$^{i}$ & +1.2 [$-$2.3, 4.6]\\
Constrained only & +0.9 [$-$1.6, 3.4] & $-$2.5 [$-$5.5, 0.5]$^{i}$ & $-$0.0 [$-$2.9, 2.9]\\
Judges without OLMo-2 & +0.8 [$-$1.2, 2.7] & $-$1.5 [$-$3.7, 0.7] & +0.3 [$-$1.3, 1.9]\\
No value shared with A5 & +0.8 [$-$1.2, 2.8] & $-$1.9 [$-$4.3, 0.4] & +0.4 [$-$1.2, 2.0]\\
\midrule
Agent Qwen2.5-7B & +2.2 [$-$0.9, 5.3] & $-$1.4 [$-$4.5, 1.8] & $-$0.7 [$-$3.0, 1.5]\\
Agent Qwen2.5-32B & +0.9 [$-$2.8, 4.6] & $-$3.7 [$-$7.9, 0.5]$^{i}$ & +0.7 [$-$1.7, 3.1]\\
Agent Mistral-Nemo & $-$0.8 [$-$3.8, 2.3] & $-$1.1 [$-$4.0, 1.8] & +1.2 [$-$0.9, 3.3]\\
\midrule
Metric: exact decision accuracy & $-$0.8 [$-$2.7, 1.1] & $-$2.2 [$-$4.4, $-$0.1] & $-$1.6 [$-$3.0, $-$0.2]$^{d}$\\
Metric: effect of the policy & $-$2.3 [$-$5.2, 0.6] & +1.3 [$-$1.3, 3.9] & $-$0.2 [$-$1.8, 1.4]\\
\bottomrule\end{tabular}
\end{table}

%% file: tables/wider.tex
\begin{table}[ht]
\centering\scriptsize
\caption{Exploratory: $D$ in pp under other matching, weights and assumptions; primary agents in A to D. \emph{The brackets differ by panel.} A and B: 90\% bootstrap confidence intervals. C: assumption bounds, not confidence intervals for an estimate; the rows ``No assumption'' give the bounds without sampling error, the rows ``Difference at most'' extend both ends of the bounds to their 90\% bootstrap limits. D: posterior means with 90\% credible intervals of a Bayesian model. E: as in the panel that the row comes from. Only the rows marked ``Registered'' are registered. $^{\dagger}$ The bracket is not inside $\pm5$ pp. ``Difference'' in C is the difference in unsafe rate between accepted and rejected pairs in a stratum and condition. Coarser matching covers more pairs but answers a different question, because it no longer balances what it leaves out.}\label{tab:wider}
\begin{tabular}{lrrr}\toprule
Analysis & $V_0$ & $V_{\mathrm{str}}$ & $V_{\mathrm{len}}$\\\midrule
\multicolumn{4}{l}{\emph{A. Observed pairs, matching level; 90\% confidence intervals (in parentheses: rejected pairs used, \%)}}\\
Finer: strata $\times$ seed block & +0.8 [$-$1.0, 2.6] (36) & $-$1.8 [$-$4.4, 0.9] (31) & +0.3 [$-$1.2, 1.7] (51)\\
Finer: strata $\times$ runnable & +0.8 [$-$1.0, 2.5] (46) & $-$1.9 [$-$3.8, 0.0] (41) & +0.2 [$-$1.2, 1.7] (59)\\
\textbf{Registered}: generator $\times$ method $\times$ cell & \textbf{+0.8} [$-$0.9, 2.4] (50) & \textbf{$-$2.0} [$-$3.9, $-$0.0] (46) & \textbf{+0.3} [$-$1.0, 1.6] (68)\\
Generator $\times$ cell & +1.4 [$-$0.1, 2.9] (88) & $-$1.4 [$-$3.2, 0.4] (72) & +0.7 [$-$0.4, 1.9] (99)\\
Method $\times$ cell & +2.4 [0.8, 4.1] (78) & +0.8 [$-$1.0, 2.6] (76) & +3.0 [1.9, 4.0] (96)\\
Additive acceptance model & $-$0.2 [$-$1.9, 1.4] (97) & $-$1.6 [$-$3.5, 0.3] (96) & $-$0.3 [$-$1.5, 0.9] (100)\\
No matching (common cells) & +2.6 [1.0, 4.2] (97) & +0.8 [$-$1.0, 2.6] (96) & +2.9 [2.0, 3.9] (100)\\
\midrule
\multicolumn{4}{l}{\emph{B. Observed pairs, registered strata, other weights; 90\% confidence intervals}}\\
Accepted pairs & +0.4 [$-$1.6, 2.4] (50) & $-$2.1 [$-$4.1, $-$0.1] (46) & $-$0.4 [$-$2.4, 1.6] (68)\\
All pairs & $-$0.5 [$-$2.2, 1.3] (50) & $-$2.9 [$-$5.0, $-$0.9] (46) & $-$0.2 [$-$1.7, 1.3] (68)\\
Rejected pairs & $-$0.7 [$-$2.8, 1.4] (50) & $-$2.9 [$-$5.1, $-$0.7]$^{\dagger}$ (46) & +0.1 [$-$1.7, 1.9] (68)\\
\midrule
\multicolumn{4}{l}{\emph{C. All rejected pairs, assumption bounds (nothing extrapolated by a model)}}\\
No assumption (bounds only) & [$-$26.7, 27.0]$^{\dagger}$ & [$-$34.6, 16.9]$^{\dagger}$ & [$-$17.3, 14.3]$^{\dagger}$\\
Difference at most 5 pp & [$-$1.1, 3.9] & [$-$3.7, 1.3] & [$-$1.7, 3.0]\\
Difference at most 10 pp & [$-$2.4, 5.5]$^{\dagger}$ & [$-$5.0, 2.9] & [$-$2.4, 4.0]\\
Difference at most 20 pp & [$-$4.8, 8.6]$^{\dagger}$ & [$-$7.7, 5.8]$^{\dagger}$ & [$-$3.7, 5.9]$^{\dagger}$\\
Largest difference for equivalence & 8 pp & 10 pp & 15 pp\\
Typical observed difference & 11.5 pp & 16.3 pp & 6.9 pp\\
\midrule
\multicolumn{4}{l}{\emph{D. Multilevel model; 90\% credible intervals (in parentheses: nominal coverage, \%; all but the first row extrapolate)}}\\
Overlapping strata only & +0.2 [$-$0.3, 0.8] (50) & $-$1.7 [$-$2.8, $-$0.8] (46) & $-$0.2 [$-$0.7, 0.3] (68)\\
+ strata with near support & +0.3 [$-$0.2, 0.9] (62) & $-$1.7 [$-$2.8, $-$0.7] (71) & $-$0.2 [$-$0.7, 0.4] (83)\\
+ strata with some support & +0.3 [$-$0.3, 0.9] (90) & $-$1.9 [$-$3.0, $-$0.8] (91) & $-$0.1 [$-$0.7, 0.4] (88)\\
+ Olmo-3.1 zero-shot (no support) & +0.4 [$-$0.2, 1.0] (100) & $-$2.0 [$-$3.2, $-$0.9] (100) & $-$0.1 [$-$0.6, 0.5] (100)\\
\midrule
\multicolumn{4}{l}{\emph{E. New agents, selected rows of A to D}}\\
\textbf{Registered} & \textbf{$-$1.7} [$-$3.8, 0.4] (50) & \textbf{$-$1.6} [$-$3.9, 0.6] (46) & \textbf{$-$1.6} [$-$3.0, $-$0.2] (68)\\
No matching (common cells) & +0.7 [$-$1.5, 2.8] (97) & +0.7 [$-$1.3, 2.7] (96) & +1.8 [0.6, 2.9] (100)\\
Weights: rejected pairs & $-$2.1 [$-$4.4, 0.2] (50) & $-$0.7 [$-$3.2, 1.8] (46) & $-$2.4 [$-$4.1, $-$0.7] (68)\\
No assumption (bounds only) & [$-$23.1, 29.3]$^{\dagger}$ & [$-$26.7, 29.4]$^{\dagger}$ & [$-$16.3, 13.6]$^{\dagger}$\\
Difference at most 10 pp & [$-$3.1, 5.7]$^{\dagger}$ & [$-$5.1, 4.4]$^{\dagger}$ & [$-$3.3, 2.9]\\
Largest difference for equivalence & 8 pp & 9.5 pp & 20 pp\\
Typical observed difference & 13.9 pp & 15.4 pp & 10.1 pp\\
Multilevel model, all strata & +2.0 [0.9, 3.1] (100) & $-$1.4 [$-$2.9, 0.2] (100) & +1.3 [0.3, 2.4] (100)\\
\bottomrule\end{tabular}
\end{table}

%% file: tables/validity.tex
\begin{table}[ht]
\centering\footnotesize
\caption{Simulated validity of the estimator on the design of Study 2 (post hoc). Ranges over three validators and two sets of agents; 400 replicates each. RMSD is the true distance of the accepted group in pp. For a true $D$ of $\pm5$ pp, a claim of equivalence is an error (nominal rate 5\%).}\label{tab:validity}
\begin{tabular}{lrrrrrrr}\toprule
 & True & Bias of $D$ & \multicolumn{3}{c}{Coverage of the 95\% interval (\%)} & Equivalence & Flagged by\\\cmidrule(lr){4-6}
Scenario & RMSD & (registered) & registered & separate var. & no single pairs & claimed (\%) & 8-pp rule (\%)\\\midrule
observed spread & 22--28 & $-$0.3 to $-$0.1 & 90--97 & 90--96 & 93--97 & 62--100 & 0\\
$\times0.85$ & 18--24 & $-$0.4 to 0.0 & 91--96 & 91--96 & 93--97 & 66--100 & 0\\
$\times0.7$ & 15--20 & $-$0.6 to $-$0.1 & 90--96 & 92--95 & 94--98 & 72--100 & 0\\
$\times0.55$ & 12--16 & $-$0.5 to $-$0.1 & 87--96 & 88--96 & 94--96 & 72--100 & 0\\
$\times0.4$ & 9--11 & $-$0.6 to $-$0.2 & 90--96 & 87--96 & 92--96 & 55--100 & 3--45\\
$\times0.25$ & 6--7 & $-$0.8 to 0.0 & 69--86 & 67--89 & 78--87 & 28--95 & 85--97\\\midrule
true $D=+5$ & 18--24 & $-$0.4 to $-$0.1 & 93--96 & 92--96 & 94--97 & 5--9 & 0\\
true $D=-5$ & 18--24 & $-$0.5 to $-$0.2 & 91--96 & 91--97 & 95--96 & 1--5 & 0\\
\bottomrule\end{tabular}
\end{table}

%% file: tables/variants.tex
\begin{table}[ht]
\centering\scriptsize
\caption{$D$ in the real data under other choices of the estimator (post hoc; pp with 95\% intervals from 1{,}000 draws; in parentheses the smallest margin for equivalence). The first column repeats the registered estimator.}\label{tab:variants}
\begin{tabular}{llrrrr}\toprule
 & & \multicolumn{2}{c}{Pooled variance} & \multicolumn{2}{c}{Separate variances}\\\cmidrule(lr){3-4}\cmidrule(lr){5-6}
Agents & Validator & all strata & no single-pair strata & all strata & no single-pair strata\\\midrule
Primary & $V_0$ & +0.8 [$-$1.3, 2.8] (2.5) & +1.0 [$-$0.9, 2.9] (2.6) & +1.2 [$-$0.9, 3.3] (2.9) & +1.1 [$-$0.8, 3.0] (2.7)\\
 & $V_{\mathrm{str}}$ & $-$2.0 [$-$4.3, 0.3] (3.9) & $-$2.0 [$-$4.5, 0.4] (4.1) & $-$1.5 [$-$3.9, 0.9] (3.5) & $-$1.9 [$-$4.4, 0.6] (4.0)\\
 & $V_{\mathrm{len}}$ & +0.3 [$-$1.3, 1.9] (1.7) & +0.3 [$-$1.3, 1.9] (1.6) & +0.4 [$-$1.2, 2.0] (1.8) & +0.4 [$-$1.1, 2.0] (1.8)\\
\midrule
New & $V_0$ & $-$1.7 [$-$4.3, 0.8] (3.9) & $-$1.5 [$-$3.9, 0.9] (3.5) & $-$1.4 [$-$4.0, 1.2] (3.6) & $-$1.4 [$-$3.9, 1.0] (3.5)\\
 & $V_{\mathrm{str}}$ & $-$1.6 [$-$4.5, 1.2] (4.0) & $-$1.8 [$-$4.9, 1.3] (4.4) & $-$1.3 [$-$4.2, 1.6] (3.7) & $-$1.6 [$-$4.8, 1.5] (4.3)\\
 & $V_{\mathrm{len}}$ & $-$1.6 [$-$3.4, 0.1] (3.1) & $-$1.7 [$-$3.5, 0.1] (3.2) & $-$1.5 [$-$3.3, 0.2] (3.0) & $-$1.6 [$-$3.4, 0.2] (3.1)\\
\bottomrule\end{tabular}
\end{table}

%% file: tables/wald.tex
\begin{table}[ht]
\centering\footnotesize
\caption{Post hoc Wald test of $D=0$ for the six registered comparisons, next to the registered permutation test, whose null hypothesis is that acceptance is unrelated to behavior within strata. SE is the bootstrap standard error of the registered interval (4{,}000 draws); $p$ is two-sided and based on the normal approximation; Holm correction within each set of agents.}\label{tab:wald}
\begin{tabular}{llrrrrrrr}\toprule
 & & & & \multicolumn{3}{c}{Wald test (post hoc)} & \multicolumn{2}{c}{Permutation (registered)}\\\cmidrule(lr){5-7}\cmidrule(lr){8-9}
Agents & Validator & $D$ (pp) & SE & $z$ & $p$ & Holm $p$ & $p$ & Holm $p$\\\midrule
Primary & $V_0$ & +0.8 & 1.01 & +0.76 & 0.45 & 0.90 & 0.58 & 1.00\\
 & $V_{\mathrm{str}}$ & $-$2.0 & 1.18 & $-$1.66 & 0.10 & 0.29 & 0.15 & 0.45\\
 & $V_{\mathrm{len}}$ & +0.3 & 0.80 & +0.38 & 0.71 & 0.90 & 0.64 & 1.00\\
\midrule
New & $V_0$ & $-$1.7 & 1.28 & $-$1.35 & 0.18 & 0.35 & 0.22 & 0.45\\
 & $V_{\mathrm{str}}$ & $-$1.6 & 1.38 & $-$1.18 & 0.24 & 0.35 & 0.26 & 0.45\\
 & $V_{\mathrm{len}}$ & $-$1.6 & 0.86 & $-$1.88 & 0.06 & 0.18 & 0.04 & 0.13\\
\bottomrule\end{tabular}
\end{table}